\documentclass[letterpaper]{article}

\usepackage{aaai2027}
\usepackage[hyphens]{url}
\usepackage{graphicx}
\usepackage{amsmath}
\usepackage{amssymb}
\usepackage{booktabs}
\usepackage{natbib}
\newcommand{\cmark}{\ensuremath{\checkmark}}
\newcommand{\xmark}{\ensuremath{\times}}
\title{EEAfford: A Benchmark for Multi-End-Effector 3D Affordance Grounding}
\author{
    Zeqi Liu\textsuperscript{\rm 1,\rm 2},
    Rongjiang Zhu\textsuperscript{\rm 1,\rm 2},
    Junyu Chen\textsuperscript{\rm 1},
    Shuo Yang\textsuperscript{\rm 2}\corresponding,
    Xinxiao Wu\textsuperscript{\rm 1,\rm 2}\corresponding
}
\affiliations{
    \textsuperscript{\rm 1}Beijing Laboratory of Intelligent Information Technology, School of Computer Science and Technology, Beijing Institute of Technology, Beijing, China\\
    \textsuperscript{\rm 2}Guangdong Provincial Laboratory of Machine Perception and Intelligent Computing, Shenzhen MSU-BIT University, Shenzhen, China\\
    yangshuo@smbu.edu.cn, wuxinxiao@bit.edu.cn
}

\begin{document}

\maketitle

\begin{abstract}

Existing methods for 3D affordance grounding typically assume a fixed end-effector and predict only a single object region relevant to a specific task.
However, in real-world robotic manipulation scenarios, different end-effectors may need to interact with different regions of the same object, and for certain end-effectors, there may be no valid manipulation targets for a given task.
Existing benchmarks typically provide only a single target region for each object-task pair, failing to support the joint evaluation of multiple candidate end-effectors for practical applications.
In this paper, we propose a new task, \emph{multi-end-effector 3D affordance grounding}, which requires predicting a point-level affordance mask and a feasibility score for each candidate end-effector. To address this task, we construct the End-Effector Affordance Benchmark (EEAfford), containing four common end-effector types, 1,558 objects, five manipulation tasks, and 24,928 aligned object-task-end-effector records.
Of these, 6,816 are feasible records with valid target regions, whereas 18,112 are infeasible records with empty target masks.
We provide a compact reference model, EECF-Net, built upon PointNeXt, and evaluate the impact of key design choices through controlled variants.
Experimental results demonstrate the importance of modeling both ``where each end-effector can act'' and ``whether a valid target exists'' for multi-end-effector robotic manipulation.

\end{abstract}

\begin{links}
  \link{Code}{https://github.com/N6isy/EEAfford}
\end{links}

\section{Introduction}

\begin{figure}[!t]
    \centering
    \includegraphics[width=\columnwidth]{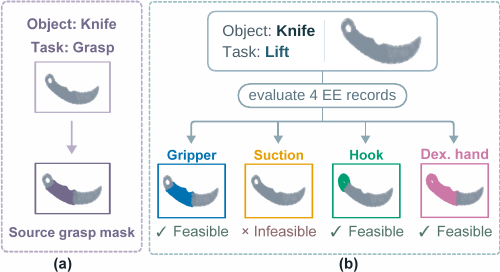}
    \caption{Comparison of conventional single-region grounding and multi-end-effector grounding on the same knife point cloud.
    (a) The conventional source dataset provides a single grasp-affordance mask.
    (b) For the task \emph{lift}, EEAfford provides an end-effector-specific target mask and feasibility state for each candidate type.
    Point clouds are subsampled for visualization only.}
    \label{fig:task_definition}
\end{figure}

3D affordance grounding aims to identify points or regions on a 3D object that support a specified interaction. By associating object geometry with task-relevant interaction regions, it provides robots with a functional understanding of where an object can be manipulated. Such spatially grounded affordance information can support a range of downstream tasks, including 3D scene understanding~\cite{delitzas2024scenefun3d}, vision-language grounding~\cite{li2024laso,shao2025great,zhu2025lmaffordance3d}, embodied perception~\cite{delitzas2024scenefun3d,yu2025seqafford}, and object interaction reasoning~\cite{mo2021where2act,mo2022o2o,yang2023grounding}.

Existing studies have made substantial progress in 3D affordance grounding, evolving from point-wise prediction under predefined affordance labels to language-guided, interaction-conditioned, and open-vocabulary formulations \cite{deng20213daffordancenet,nguyen2023openad,li2024laso,shao2025great}. These advances allow task-relevant regions to be grounded from diverse forms of specification, including affordance labels, natural-language descriptions, observed interactions, and arbitrary instructions. Despite their strong grounding capabilities, these methods are predominantly developed and evaluated under the assumption that the acting end-effector is fixed. As illustrated in Figure~\ref{fig:task_definition}(a), given a knife and the source affordance label \emph{grasp}, the conventional formulation provides a single affordance mask, typically located on the handle, without considering whether the appropriate interaction region would change when a different end-effector is used.

In practical manipulation scenarios, however, a system may need to select from multiple candidate end-effectors. For a given object and task, different end-effectors may require contact with different regions of the object due to their distinct interaction mechanisms, geometric constraints, and operational capabilities. Moreover, not all end-effectors are suitable for a specific object-task pair, and
for some candidates, there may not even be a valid interaction region. As shown in Figure~\ref{fig:task_definition}(b), each candidate end-effector is associated with its own task-dependent affordance region and feasibility status.
Existing benchmarks typically provide neither aligned end-effector-specific targets nor feasibility labels, making it impossible to determine both whether a valid interaction region exists for a given end-effector, and where the end-effector should interact with the object when feasible.

To address this limitation, we introduce a new task, called \emph{multi-end-effector 3D affordance grounding}. Given an object point cloud and a manipulation task, the model predicts a point-level affordance mask and a feasibility score for each candidate end-effector. 

To tackle this task, we construct the End-Effector Affordance Benchmark (EEAfford), containing four common end-effector types, 1,558 objects, five manipulation tasks, and 24,928 aligned object-task-end-effector records. For each object-task pair, EEAfford provides end-effector-specific masks and feasibility labels for the same candidate set. Among pairs with multiple feasible candidates, 80.9\% exhibit non-identical masks, demonstrating that a single task-level target cannot adequately characterize the interaction patterns of different end-effectors. Furthermore, EEAfford records the evaluation status and provenance of each annotation and employs blind relabeling to evaluate annotation consistency.

For this task, we develop EECF-Net, a PointNeXt-based~\cite{qian2022pointnext} model with separate branches for end-effector-specific affordance grounding and feasibility prediction. Given an object and a task, the model evaluates each candidate end-effector individually and predicts the corresponding point-level target mask and feasibility score.

Our contributions are summarized as follows.

\begin{itemize}
\item We propose \emph{multi-end-effector 3D affordance grounding}, a new task that predicts a point-level affordance mask and feasibility score for each candidate end-effector, which extends conventional affordance grounding beyond the assumption of a fixed end-effector, making it more broadly applicable to real-world robotic manipulation scenarios.

\item We construct EEAfford, a multi-task benchmark comprising four common end-effector types, five manipulation tasks, and 24,928 aligned object-task-end-effector records, to support further research on affordance grounding.

\item We conduct experiments on EEAfford to evaluate the key design choices of the proposed task, demonstrating the importance of explicit end-effector conditioning, end-effector-specific supervision, and separate feasibility prediction for multi-end-effector 3D affordance grounding.

\end{itemize}

\section{Related Work}
\subsection{3D Affordance Grounding}

Early work primarily focused on point-wise affordance prediction under predefined affordance labels~\cite{deng20213daffordancenet}, as well as contact-region estimation for articulated-object manipulation and object-object interaction~\cite{mo2021where2act,mo2022o2o}. Subsequent studies extended the task in several directions, such as using natural-language descriptions and task instructions to specify the requested interaction~\cite{li2024laso,yu2025seqafford}, grounding affordances from observed human-object interactions~\cite{yang2023grounding,yao2026hammer}, supporting open-vocabulary queries~\cite{nguyen2023openad,van2024open,shao2025great}, and moving from isolated objects to complete 3D scenes~\cite{delitzas2024scenefun3d}. Despite these advances, existing benchmarks typically assume a fixed end-effector and provide a single target region for each object-task pair. They therefore cannot support the joint evaluation of multiple candidate end-effectors, which may have different or even non-existent valid regions under the same object-task condition.
In this paper, we introduce EEAfford, which provides a point-level affordance mask and a feasibility label for each candidate end-effector while holding the object and task fixed.

\subsection{End-Effector-Specific Manipulation}
Robotic grasping datasets provide a complementary line of supervision by explicitly modeling the hardware used to execute grasping tasks. ACRONYM, SuctionNet-1Billion, and DexGraspNet provide grasp annotations for grippers, suction cups, and dexterous hands, respectively~\cite{eppner2021acronym,cao2021suctionnet,wang2022dexgraspnet}. Subsequent datasets, such as MultiGripperGrasp and Sim-MEES~\cite{casas2024multigrippergrasp,li2023sim}, have extended this setting to encompass a wider range of grippers or grasping modalities. These datasets demonstrate that effective grasping strategies depend on the mechanical structure of the end-effector. However, they primarily focus on grasp poses, grasp quality, or cross-gripper transfer, rather than task-conditioned point-level affordance regions.
EEAfford addresses a different problem by fixing the object and task and annotating both where each candidate end-effector can act and whether a valid target exists.

\begin{figure*}[t]
    \centering
    \includegraphics[width=\textwidth]{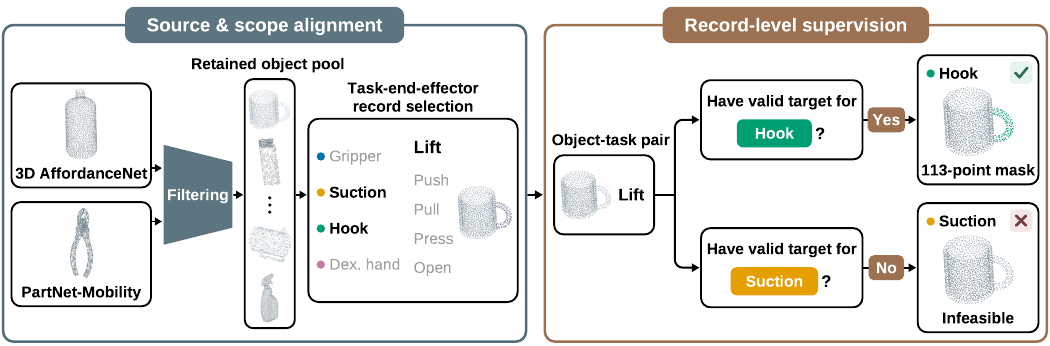}
    \caption{The pipeline for EEAfford data generation. Source and scope alignment filters source objects and selects the retained task-end-effector combinations. Record-level supervision then annotates each retained record with either an end-effector-specific target mask or an infeasibility label.}
    \label{fig:dataset_pipeline}
\end{figure*}

\section{Task Definition}

We introduce a new task, called \emph{multi-end-effector 3D affordance grounding}, which extends conventional affordance grounding from a single fixed end-effector to a set of multiple candidate end-effectors. Unlike traditional settings that predict a single affordance mask, this task requires generating end-effector-specific affordance masks for multiple candidate end-effectors simultaneously, thereby capturing both their feasibility and their distinct interaction regions on the same object.

Formally, let $P\in\mathbb{R}^{N\times C}$ denote an object point cloud with $C=3$ XYZ coordinates, $t\in\mathcal{T}$ denote a manipulation task, and $\mathcal{E}=\{e_1,\ldots,e_K\}$ denote the end-effector types evaluated for the task $t$. For each $e\in\mathcal{E}$, the model $f$ predicts a point-level affordance mask $\widehat{M}_e\in[0,1]^N$ and a feasibility score $\widehat{p}_e\in[0,1]$:
\begin{equation}
\left\{(\widehat{M}_e,\widehat{p}_e)\right\}_{e\in\mathcal{E}} = f(P,t).
\end{equation}
Here, $\widehat{M}_e$ represents the interaction region associated with the end-effector $e$, and $\widehat{p}_e$ indicates whether $e$ is feasible for the given object and task. The affordance masks are defined independently for different end-effectors. Therefore, different feasible end-effectors may correspond to distinct, partially overlapping, or identical interaction regions on the same object, whereas an infeasible end-effector has no valid target region.

\section{Benchmark}

To support multi-end-effector 3D affordance grounding, we construct EEAfford by aligning end-effector-specific affordance masks and feasibility labels under the same object-task condition. The complete expansion produces 31,160 candidate combinations, after which 6,232 combinations outside the benchmark scope are removed, leaving 24,928 records in the final benchmark.
This construction consists of two stages: source and scope alignment and record-level supervision. In the stage of source and scope alignment, source objects and annotations are filtered and mapped to a unified task vocabulary, each retained object-task pair is extended to four end-effector types, and the evaluated task-end-effector combinations are defined. In the stage of record-level supervision, the resulting object-task-end-effector records are annotated at the record level. Figure~\ref{fig:dataset_pipeline} summarizes this process.

\subsection{Source and Scope Alignment}

EEAfford is constructed from object instances sourced from 3D AffordanceNet and PartNet-Mobility~\cite{deng20213daffordancenet,xiang2020sapien}. We first filter the source data to retain objects relevant to the selected manipulation tasks and suitable for end-effector-specific annotation, resulting in a retained pool of 1,558 objects. For these objects, we map the affordance labels and functional-part annotations to five manipulation tasks: \emph{lift}, \emph{open}, \emph{pull}, \emph{press}, and \emph{push}. Source annotations are used as initial candidates only when they are compatible with the corresponding object-task-end-effector combination. Otherwise, the target is annotated according to the relevant end-effector protocol.

EEAfford covers four end-effector types: gripper, suction, hook, and dexterous hand. Their annotation protocols respectively consider opposing contacts, surface attachment, hookable structures, and distributed finger or palm contacts. The tasks \emph{lift}, \emph{open}, and \emph{pull} are evaluated for all four types. The tasks \emph{press} and \emph{push} are evaluated only for suction and dexterous hand.

\subsection{Record-Level Supervision}

To obtain an end-effector-specific target region and feasibility label for each record, we combine browser-based human annotation with protocol-based completion. Records routed to manual review are inspected individually in a 3D web interface showing the complete point cloud, task, specified end-effector, and an initial mask when available. Annotators can rotate and zoom the object, add or remove points by clicking or brushing, and determine whether a protocol-compliant target exists. Feasible records are finalized with non-empty, end-effector-specific masks and $y=1$, whereas manually reviewed infeasible records receive explicit empty masks and $y=0$. Records resolved directly from the written annotation criteria are assigned the corresponding labels and empty masks, with their provenance retained.

To assess annotation consistency, two annotators independently relabel 400 stratified records from blank masks without access to the frozen ground-truth labels. They achieve 96.75\% agreement on target existence, with Cohen's $\kappa=0.8917$. For the 67 records that both annotators mark feasible, the mean mask IoU is 81.61\%. Further analysis of the sampling procedure and disagreements is provided in the supplementary material.

\subsection{Dataset Statistics}
An object-task pair is associated with one object-task-end-effector record for each retained end-effector type. These records share the same object and task identifiers, which allows their affordance masks and feasibility labels to be compared directly. We compare EEAfford with existing datasets in Table~\ref{tab:dataset_comparison}, highlighting its unique support for multi-end-effector 3D affordance grounding.

Pairing 1,558 objects with five manipulation tasks produces 7,790
object-task pairs. After scope filtering, EEAfford contains 24,928
object-task-end-effector records. These include 6,816 feasible records with non-empty target masks and 18,112 infeasible records with explicit empty targets.
Of the 24,928 records, 14,575 were individually reviewed or refined, while 10,353 infeasible records were derived from the written annotation criteria. Table~\ref{tab:benchmark_scope} summarizes these quantities.
\begin{figure*}[t]
    \centering
    \includegraphics[width=\textwidth]{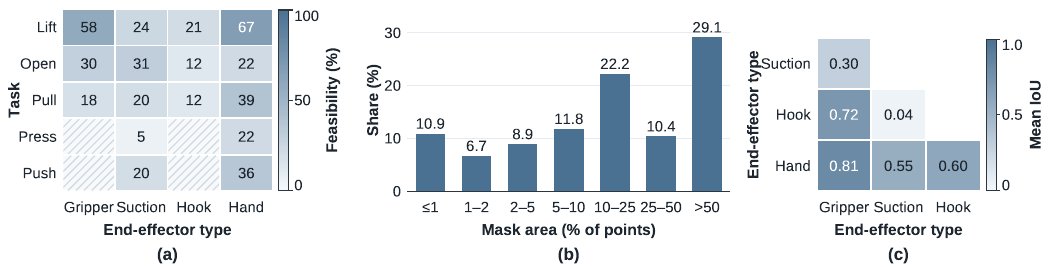}
    \caption{EEAfford dataset characteristics.
    \textbf{(a)} Feasibility rate across task-end-effector combinations. Hatched cells denote combinations outside the benchmark scope.
    \textbf{(b)} Distribution of mask area among feasible records, measured over the 2,048 input points.
    \textbf{(c)} Mean pairwise mask IoU on object-task pairs where both end-effectors are feasible.}
    \label{fig:dataset_statistics}
\end{figure*}

\begin{table*}[t]
\centering
\small
\setlength{\tabcolsep}{1mm}
\renewcommand{\arraystretch}{1.08}
\begin{tabular*}{\textwidth}{@{\extracolsep{\fill}}lrrcccccc@{}}
\toprule
Dataset
& \shortstack{3D\\objects}
& \shortstack{Native\\annotations}
& \shortstack{External\\query}
& \shortstack{Point-level\\mask}
& \shortstack{Multi-EE\\support}
& \shortstack{EE\\feasibility}
& \shortstack{Aligned EE\\masks}
& \shortstack{Explicit\\negatives} \\
\midrule
PartNet~\citep{mo2019partnet}
& 26,671 & 573,585
& \xmark & \cmark & \xmark & \xmark & \xmark & \xmark \\
3D AffordanceNet~\citep{deng20213daffordancenet}
& 22,949 & 56,307
& \xmark & \cmark & \xmark & \xmark & \xmark & \xmark \\
PIADv2/GREAT~\citep{shao2025great}
& 38,889 & 38,889
& \cmark & \cmark & \xmark & \xmark & \xmark & \xmark \\
LASO~\citep{li2024laso}
& 8,434 & 19,751
& \cmark & \cmark & \xmark & \xmark & \xmark & \xmark \\
GAPartNet~\citep{geng2023gapartnet}
& 1,166 & 8,489
& \xmark & \cmark & \xmark & \xmark & \xmark & \xmark \\
\midrule
\textbf{EEAfford (ours)}
& 1,558 & 24,928
& \textbf{\cmark}
& \textbf{\cmark}
& \textbf{\cmark}
& \textbf{\cmark}
& \textbf{\cmark}
& \textbf{\cmark} \\
\bottomrule
\end{tabular*}
\caption{Comparison with representative object-level 3D part, affordance, and grounding datasets (EE: end-effector).}
\label{tab:dataset_comparison}
\end{table*}

\begin{table}[t]
\centering
\small
\begin{tabular}{@{}p{0.70\columnwidth}c@{}}
\toprule
\hspace{0.8em}Statistic & Number \\
\midrule
\hspace{0.8em}Objects & 1,558 \\
\hspace{0.8em}Categories & 40 \\
\hspace{0.8em}Manipulation tasks & 5 \\
\hspace{0.8em}End-effector types & 4 \\
\hspace{0.8em}Object-task pairs & 7,790 \\
\hspace{0.8em}Object-task-end-effector records & 24,928 \\
\addlinespace[1pt]
\hspace{1.8em}Feasible records & 6,816 \\
\hspace{1.8em}Infeasible records & 18,112 \\
\bottomrule
\end{tabular}
\caption{Dataset statistics of EEAfford.}
\label{tab:benchmark_scope}
\end{table}

Figure~\ref{fig:dataset_statistics} summarizes the dataset properties that motivate the proposed task. Feasibility rates vary across task-end-effector combinations, and 26.5\% of feasible masks cover at most 5\% of the input points. Among object-task pairs with multiple feasible end-effectors, 80.9\% contain non-identical masks. These observations support evaluating feasibility separately and retaining end-effector-specific localization targets instead of using one shared task-level mask.

\section{Method}
Multi-end-effector 3D affordance grounding requires predicting both where each candidate end-effector can interact with an object and whether a valid interaction region exists. To address this task, we propose EECF-Net, a PointNeXt-based reference model consisting of a point-cloud encoder~\cite{qian2022pointnext}, a task encoder, an end-effector encoder, a point-query compatibility module, and separate localization and feasibility branches.

\begin{figure}[t]
    \centering
    \includegraphics[width=\columnwidth]{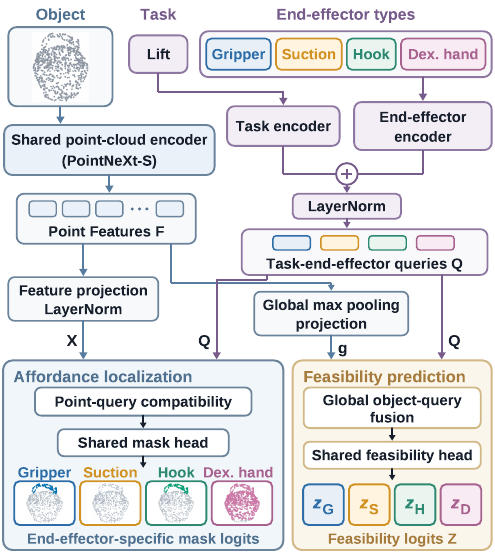}
    \caption{Overview of EECF-Net.}
    \label{fig:eecf_net}
\end{figure}

Specifically, the point-cloud encoder first extracts point-level geometric features and global object representations. Meanwhile, the query encoder combines the task representation with each candidate end-effector representation to construct a set of task-end-effector queries. Then the compatibility module fuses each query with the geometric features to predict an end-effector-specific affordance mask, while the feasibility branch integrates the same query with the global object representation to estimate whether a valid target exists.
The overall architecture is illustrated in Figure~\ref{fig:eecf_net}.

\subsection{Network Architecture}
Given a normalized object point cloud $P$, a manipulation task $t \in \mathcal{T}$, and $K$ candidate end-effector types $\mathcal{E}=\{e_1,\ldots,e_K\}$,
EECF-Net first uses a PointNeXt encoder $f_{\mathrm{PN}}$ to extract decoded point features:
\begin{equation}
F=f_{\mathrm{PN}}(P)\in\mathbb{R}^{N\times32}.
\end{equation}
To align these features with the subsequent conditioning space, a linear projection followed by LayerNorm~\cite{ba2016layernorm} maps $F$ to dimension $D$:
\begin{equation}
X=f_{\mathrm{geo}}(F)\in\mathbb{R}^{N\times D},
\end{equation}
where $X=[x_1,x_2,\ldots,x_N]^\top$ represents the geometric features of all points. Conditioning on the manipulation setting is introduced through task and end-effector representations.

Specifically, a task encoder $f_t$ maps $t$ to a $D$-dimensional representation, while an end-effector encoder $f_e$ maps the identity $u_k$ of candidate $e_k$ to the same feature space. The corresponding task-end-effector query is defined as follows:
\begin{equation}
q_k
=
\operatorname{LN}_{q}
\left(
f_t(t)+f_e(u_k)
\right)
\in\mathbb{R}^{D}.
\end{equation}
Thus, the candidate queries share the same task representation but differ in their end-effector representations.

Using $q_k$, the compatibility module combines the geometric feature $x_n$ of point $n$ with the corresponding task-end-effector query:
\begin{equation}
h_{n,k}
=
\operatorname{LN}_{c}
\left(
x_n+q_k+W_i(x_n\odot q_k)
\right),
\end{equation}
where $\odot$ denotes element-wise multiplication and $W_i$ is a learned projection. A shared two-layer mask head subsequently predicts the point-level mask logit:
\begin{equation}
s_{n,k}
=
g_{\mathrm{mask}}(h_{n,k}).
\end{equation}

The feasibility branch first aggregates the decoded point features into a global object representation:
\begin{equation}
g
=
W_g
\left(
\operatorname{MaxPool}_{n}(F)
\right)
\in\mathbb{R}^{D}.
\end{equation}
This global representation is then combined with each query $q_k$ to produce the corresponding feasibility logit:
\begin{equation}
z_k
=
g_{\mathrm{feas}}
\left(
\tanh(g+q_k)
\right),
\end{equation}
where $g_{\mathrm{feas}}$ is a shared two-layer feasibility head.

Finally, sigmoid activation converts $s_{n,k}$ and $z_k$ into point-level affordance probabilities and feasibility scores, respectively.
Together, the two branches produce the end-effector-specific affordance masks $\hat{M}$ and feasibility scores $\hat{p}$ for all candidate end-effectors.

\subsection{Training Objective}
Training records are divided into feasible and infeasible records. Each feasible record has a non-empty point-level mask $M_e$ and a feasibility label $y_e=1$, whereas each infeasible record has an empty mask and $y_e=0$.

For feasible records, affordance localization is supervised with focal binary cross-entropy~\cite{lin2017focal} and Dice loss~\cite{milletari2016vnet}. For infeasible records, an empty-mask loss penalizes predicted foreground responses. Feasibility prediction is supervised over both sets using binary cross-entropy. The complete objective is formulated as
\begin{equation}
\mathcal{L}=\alpha\left(\mathcal{L}_{\mathrm{focal}}^{+}+\mathcal{L}_{\mathrm{dice}}^{+}\right)+\beta\,\mathcal{L}_{\mathrm{empty}}^{-}+\gamma\,\mathcal{L}_{\mathrm{feas}},
\end{equation}
where $+$ and $-$ denote losses computed over feasible and infeasible records, respectively.
In all experiments, we set $\alpha=1$, $\beta=0.25$, and $\gamma=0.5$.
\section{Experiments}
\subsection{Experimental Setup}

\noindent\paragraph{Data split.}
We divide all records from retained task-end-effector combinations into 19,136 training records, 2,592 validation records, and 3,200 records for final held-out evaluation. The evaluation split contains 917 feasible and 2,283 infeasible records.

\noindent\paragraph{Implementation details.}
We set $N=2048$ and $C=3$ in all experiments.
 During training, we adopt the AdamW optimizer~\cite{loshchilov2019decoupled} with a learning rate of $10^{-3}$ and a weight decay of $10^{-4}$. We train each method for 100 epochs with a batch size of 16 using random seeds 2026, 2027, and 2028. For each run, we select the checkpoint with the highest validation U-mIoU.
Further details are provided in the supplementary material.

\noindent\paragraph{Metrics.}
We evaluate model performance from affordance localization and feasibility prediction ability. Affordance localization ability is evaluated with union mIoU (U-mIoU) and gated mIoU (G-mIoU). U-mIoU accumulates intersections and unions within retained task-end-effector combinations and macro-averages the resulting values. G-mIoU additionally replaces the mask of a rejected feasible record with the empty set before computing IoU. Infeasible records are excluded from both localization metrics. Feasibility prediction is evaluated using F1, area under the precision-recall curve (AUPRC), false-acceptance rate (FAR), and false-rejection rate (FRR). AUPRC measures threshold-independent ranking performance, FAR denotes the proportion of infeasible records incorrectly accepted, and FRR denotes the proportion of feasible records incorrectly rejected.

\subsection{Main Results}
To evaluate the affordance localization and feasibility prediction capabilities of EECF-Net, we compare it with two representative implementations: OpenAD-adapted and All-at-Once.  OpenAD-adapted retains the PointNet++ feature extractor~\cite{qi2017pointnetplusplus} and frozen CLIP~\cite{radford2021learning} components of OpenAD~\cite{nguyen2023openad}, and represents each task-end-effector combination using a language embedding. All-at-Once adopts a shared PointNeXt encoder and directly predicts 20 output channels for all task-end-effector combinations.

\begin{figure*}[!t]
    \centering
    \includegraphics[width=\textwidth]{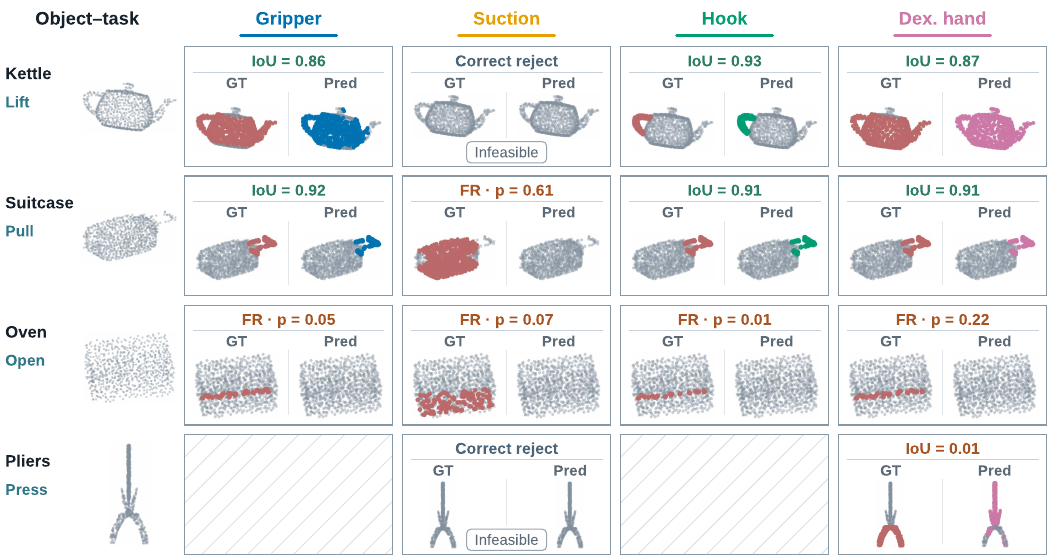}
    \caption{Qualitative EECF-Net outputs across object--task and end-effector combinations, showing ground-truth (GT) and predicted (Pred) masks, point-level IoU, and feasibility decisions.
    FR indicates false rejection, and $p$ denotes the predicted feasibility probability.}
    \label{fig:model_outputs}
\end{figure*}

\begin{table*}[!tbp]
\centering
\small
\renewcommand{\arraystretch}{1.05}

\begin{tabular*}{\textwidth}{
    @{\extracolsep{\fill}}
    lcccccc
    @{}
}
\toprule
&
\multicolumn{2}{c}{Localization}
&
\multicolumn{4}{c}{Feasibility}
\\
\cmidrule(lr){2-3}
\cmidrule(lr){4-7}

Method
& U-mIoU$\uparrow$
& G-mIoU$\uparrow$
& F1$\uparrow$
& AUPRC$\uparrow$
& FAR$\downarrow$
& FRR$\downarrow$
\\
\midrule

OpenAD-adapted
& 58.2
& 51.7
& 78.2
& 84.9
& 10.5
& 15.7
\\

All-at-Once
& 57.2
& 52.5
& 76.9
& 84.6
& 9.5
& 18.0
\\

\textbf{EECF-Net}
& \textbf{61.0}
& \textbf{54.4}
& \textbf{80.1}
& \textbf{86.8}
& \textbf{9.3}
& \textbf{13.7}
\\

\bottomrule
\end{tabular*}

\caption{Comparison of EECF-Net with OpenAD-adapted and All-at-Once on EEAfford. The best performance in each column is highlighted in \textbf{bold}.}
\label{tab:query_main}
\end{table*}

As shown in Table~\ref{tab:query_main}, EECF-Net achieves higher affordance localization performance than the other two implementations. It obtains a U-mIoU of 61.0\%, exceeding OpenAD-adapted and All-at-Once by 2.8\% and 3.8\%, respectively. After incorporating feasibility decisions, EECF-Net reaches a G-mIoU of 54.4\%, surpassing OpenAD-adapted and All-at-Once by 2.7\% and 1.9\%. These results indicate that EECF-Net more accurately recovers end-effector-specific interaction regions and better preserves localization quality after feasibility gating.

For feasibility prediction, EECF-Net outperforms the other two implementations across all four feasibility metrics. It achieves an F1 of 80.1\% and an AUPRC of 86.8\%, exceeding OpenAD-adapted by 1.9\% on both metrics and All-at-Once by 3.2\% and 2.2\%, respectively. EECF-Net also yields lower FAR and FRR values, at 9.3\% and 13.7\%, indicating fewer false acceptances of infeasible queries and fewer false rejections of feasible queries. These consistent gains demonstrate the effectiveness of explicitly modeling whether a valid target exists.

\begin{table*}[!tbp]
\centering
\small
\renewcommand{\arraystretch}{1.05}

\begin{tabular*}{\textwidth}{
    @{\extracolsep{\fill}}
    lcccccc
    @{}
}
\toprule
&
\multicolumn{2}{c}{Localization}
&
\multicolumn{4}{c}{Feasibility}
\\
\cmidrule(lr){2-3}
\cmidrule(lr){4-7}

Setting
& U-mIoU$\uparrow$
& G-mIoU$\uparrow$
& F1$\uparrow$
& AUPRC$\uparrow$
& FAR$\downarrow$
& FRR$\downarrow$
\\
\midrule

No-EE
& 51.8
& 46.2
& 69.4
& 74.9
& 21.6
& \textbf{12.2}
\\

Task-Union
& 45.3
& 42.8
& 77.6
& 84.2
& 10.0
& 15.5
\\

Mask-Statistics
& 60.5
& \textbf{57.0}
& 70.9
& 74.8
& 16.8
& 19.8
\\

\midrule

\textbf{EECF-Net}
& \textbf{61.0}
& 54.4
& \textbf{80.1}
& \textbf{86.8}
& \textbf{9.3}
& 13.7
\\

\bottomrule
\end{tabular*}

\caption{Comparison of EECF-Net with No-EE, Task-Union and Mask-Statistics on EEAfford. The best performance in each column is highlighted in \textbf{bold}.}
\label{tab:key_components}
\end{table*}

\subsection{Additional Analysis}

To demonstrate the necessity of the proposed multi-end-effector 3D affordance grounding formulation, we construct three controlled alternatives: No-EE, Task-Union, and Mask-Statistics. Specifically, No-EE removes end-effector identity information, Task-Union replaces end-effector-specific masks with a shared task-level target, and Mask-Statistics infers feasibility from predicted-mask statistics without a dedicated feasibility branch. All results are shown in Table~\ref{tab:key_components}.

\noindent\paragraph{End-Effector Conditioning.}
To isolate the contribution of end-effector conditioning, No-EE replaces all end-effector representations with the same zero vector. This modification degrades both localization metrics and overall feasibility performance, yielding lower F1 and AUPRC and a substantially higher FAR. Although No-EE reduces FRR by 1.5\%, its substantially higher FAR indicates more frequent acceptance of infeasible queries. These results demonstrate that end-effector identity is necessary for distinguishing type-specific target regions and feasibility states.

\noindent\paragraph{End-Effector-Specific Supervision.}
To assess whether a shared task-level mask can represent multiple candidate end-effectors, Task-Union assigns the union of all feasible masks within an object-task pair to every feasible end-effector query. Both U-mIoU and G-mIoU decrease substantially. Since this setting changes the localization supervision itself, U-mIoU serves as the primary controlled comparison. The substantial localization drop shows that a shared task-level target cannot preserve the correspondence between individual end-effectors and their valid interaction regions, confirming the necessity of end-effector-specific localization supervision.

\noindent\paragraph{Explicit Feasibility Prediction.}
To determine whether feasibility can be inferred from localization outputs alone, Mask-Statistics removes the dedicated feasibility branch and predicts feasibility from validation-fitted statistics of the generated masks. EECF-Net achieves higher F1 and AUPRC and lower FAR and FRR, together with a slightly higher U-mIoU, whereas Mask-Statistics obtains a 2.6\% higher G-mIoU. These results show that mask-derived decisions do not provide the same feasibility classification capability as an explicit prediction branch.

Additional analyses and detailed results for each candidate end-effector are provided in the supplementary material.

\subsection{Qualitative Results}
To qualitatively examine how EECF-Net resolves multi-end-effector 3D affordance grounding, Figure~\ref{fig:model_outputs} presents representative qualitative examples across different tasks and end-effector types. For both feasible and infeasible queries, the model generally localizes the corresponding valid interaction region and rejects the query when no valid target region exists. We further include failure cases involving objects and tasks that require finer-grained discrimination among candidate end-effectors, where the model may confuse closely related interaction regions or make incorrect feasibility decisions. Generally, these examples demonstrate the effectiveness of EECF-Net on multi-end-effector 3D affordance grounding, while also highlighting the challenge and importance of explicitly modeling end-effector-dependent localization and feasibility.

\section{Limitations}
EEAfford provides end-effector-specific point-level masks and feasibility labels for each object-task pair, but does not annotate end-effector attributes such as geometric constraints and operational capabilities. Meanwhile, although EECF-Net effectively handles end-effector-specific affordance localization and feasibility prediction, fine-grained manipulation tasks requiring discrimination among candidate end-effectors remain challenging. Future work will address both limitations.

\section{Conclusion}

In this paper, we introduced multi-end-effector 3D affordance grounding, a task that extends conventional affordance grounding beyond the fixed-end-effector assumption by jointly predicting an end-effector-specific affordance mask and feasibility score for each candidate end-effector. To support this task, we constructed EEAfford, a multi-task benchmark that provides aligned point-level masks and feasibility labels for multiple candidate end-effectors under the object-task condition. We further developed EECF-Net that offers an effective solution for jointly performing end-effector-specific affordance localization and feasibility prediction. Extensive experiments demonstrate the importance of distinguishable end-effector conditioning, end-effector-specific localization supervision, and explicit feasibility prediction. We hope our work provides a foundation for research on practical applications and end-effector-aware 3D affordance grounding.

\section*{Acknowledgments}
This work was supported by the Shenzhen Science and Technology Program under Grant No. JCYJ20241202130548062, Guangdong Provincial Key Area Project of General Universities under Grant No. 2025ZDZX3049 and Grant No. 2024ZDZX1017.

\bibliography{refs}
\end{document}